\documentclass{article}
\usepackage{preprint,times}
\usepackage{iftex}
\ifXeTeX %
  \usepackage{fontspec}
\fi

\usepackage{amsmath,amssymb,amsfonts}
\usepackage{booktabs}
\usepackage{graphicx}
\usepackage{microtype}
\usepackage{url}
\usepackage{xcolor}
\usepackage{multirow}
\usepackage{tikz}
\usetikzlibrary{positioning,arrows.meta}

\title{Content Clipping: Stabilizing Language-Model\\Training at the Data Source}

\author{Darsh J Shah \\
Amazon \\
\texttt{darshaiz@amazon.com}
\And
Tagyoung Chung \\
Amazon \\
\texttt{tagyoung@amazon.com}}

\begin{document}

\maketitle

\begin{abstract}
We propose \emph{content clipping}, an approach to localize and correct training instability owing to data
quality. The key idea is to explicitly address the relationship between model's training dynamics
and corresponding data. This relationship, expressed by out-of-distribution gradient-norm spikes,
determines which training examples to diagnose and then rewrite or filter. The diagnosis is
performed by self-agents without human annotation, which distil systematic data-quality issues from
the batches behind unstable steps into a judge. Experimental results on supervised fine-tuning and
reinforcement learning demonstrate that our approach consistently stabilizes training and improves
downstream performance, including a 22.6\% gain on AIME 2025, and robustly handles policy
collapse during reinforcement learning.
\end{abstract}

\begin{figure}[!b]
\centering
\includegraphics[width=\linewidth]{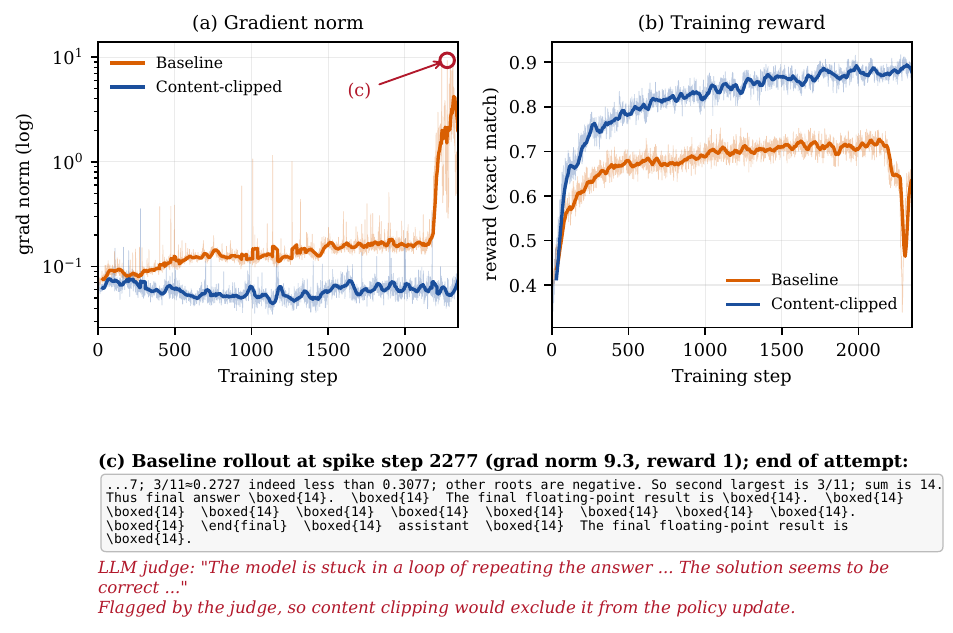}
\caption{Two GRPO runs of Qwen3.5-9B-Base on the same math prompts, identical except that the
content-clipped run excludes rollouts flagged by its judge. (a) Gradient norm (log scale) and
(b) training reward at matched steps; bold lines are 32-step rolling means over the raw traces.
(c) The end of one baseline rollout from spike step 2277 (line breaks collapsed). The model
solves the problem and earns full reward. It then cannot stop, boxing the answer 17 times.
Such rollouts drive the gradient norm to 9.3, about $8\times$ its rolling mean. The
content-clipped run excludes them from the update. Training stays stable, and AIME 2024 and 2025
accuracy rise from 64.6\% to 82.3\% and from 56.0\% to 78.7\%.}
\label{fig:intro}
\end{figure}

\section{Introduction}
\label{sec:intro}

Typical training stability approaches incorporate methods to stabilize the
gradients and optimization. However, as we incorporate frontier capabilities and
challenging environments, these typical approaches prove to be superficial. For
instance, advantage clipping during GRPO reinforcement learning, while intended
to create stable training regimes, is unable to prevent gradient-norm spikes
from step by step optimization. By carefully addressing the relationship between
a model and its training data, we may be able to better address this issue at
the source.

A straightforward approach to understand the impact of data quality can be to
apriori decontaminate training data. This strategy, however, does not account for
the different relationships between the data and model being trained.
Furthermore, training algorithms like reinforcement learning, produce data in an
online manner that necessitates a more intimate approach.

Therefore, we propose to explicitly address the relationship between model's
training dynamics and corresponding data. We hypothesize that decontaminating
training data in a model-specific manner allows for efficient and surgical
modifications to enable more stable model training. Specifically, in this paper,
we develop self-agents to attribute changes in training dynamics to data quality.
For each training step that is anomalous from a training perspective, we identify
systematic data-quality issues potentially responsible for these. Keeping this
approach general, we are able to apply it to a variety of settings. By correcting
these data points through rewriting or even filtering, we are able to minimize
the exposure of the model from instability-causing instances.

Figure~\ref{fig:intro} shows two GRPO runs of Qwen3.5-9B-Base on the same set of math
prompts, identical except that one applies \emph{content clipping}. The baseline trains smoothly for
over two thousand steps, with its gradient norm near $0.13$. Near step 2200 the norm rises by
nearly two orders of magnitude, and within about one hundred steps the training reward falls
from $0.73$ to $0.46$. The content-clipped run holds its gradient norm near $0.06$ throughout, and
its reward keeps climbing to $0.89$. Panel (c) shows one rollout from the batch behind the spike
at step 2277. The problem asks for the second largest root of the second derivative of a
degree-six polynomial, written as $n/m$, and for $n+m$. The model solves it correctly: it finds
the four roots, orders them, identifies $3/11$, and answers $14$. It then cannot stop. In its
last 300 characters alone it boxes the answer 16 times, announces ``the final floating-point
result'' twice, emits a stray \texttt{\textbackslash end\{final\}}, and leaks the chat-template
token \texttt{assistant} into its own output, varying just enough that no regex repetition check fires.
The answer earns full reward, so the reward alone
would reinforce this behaviour. Our LLM judge reads each rollout and judges the
output, not the mathematics: it flags this one as stuck in a loop even while noting that ``the
solution seems to be correct,'' and content clipping removes rollouts like this one from the
policy update before they reach the optimizer. This demonstrates how in post-training our content clipping eliminates poor-quality answers
leading to stable and stronger learning.

We optimize our approach explicitly for data-quality-driven training stability.
Evaluating on downstream tasks demonstrates improving training stability
in this manner leads to significant improvements on downstream performance. We evaluate our approach on supervised fine-tuning of Qwen3.5-9B-Base
using the 4.5 million example Olmo 3 post-training mixture, as well as on reinforcement learning
using its mathematics prompts. Experiments show that our approach consistently improves training
stability over the vanilla run in both settings. In supervised fine-tuning, content clipping reduces
the 95th-percentile gradient norm by 22.6\% and raises average downstream accuracy from 45.8\% to 47.4\%,
and the resulting checkpoint adapts faster to a held-out scientific domain, starting 5.7\% higher
and staying 2.1\% ahead after training. In reinforcement learning, it improves accuracy on AIME
2024, AIME 2025, and Omega by 17.7\%, 22.6\%, and 7.9\%. Importantly, the reinforcement learning
experiments demonstrate that our method robustly handles policy collapse: the vanilla run's reward
falls from 0.690 to 0.580 as its gradient norm spikes, while the content-clipped run keeps improving
to 0.886.

\section{Related Work}
\label{sec:related}

\paragraph{Training Stability and Optimization:} Gradient-norm spikes are a
recurring operational hazard in large-scale training, and their cost compounds
superlinearly with scale. The standard mitigation stack includes gradient
clipping \citep{pascanu2013difficulty}, checkpoint restarts with batch skipping
\citep{chowdhery2023palm, touvron2023llama, team2024gemini}, mid-run optimizer
surgery \citep{zhang2022opt}, and embedding-gradient shrinkage
\citep{zeng2023glm}. Theoretical accounts ground these interventions in relaxed
smoothness and heavy-tailed gradient noise \citep{zhang2020why,
crawshaw2022robustness, cohen2021gradient}, and recent work connects spike
dynamics to optimizer state \citep{molybog2023theory} and loss curvature
\citep{gilmer2023loss}, while others isolate spike mechanisms in controlled
settings \citep{wortsman2024smallscale} and derive conditions that suppress them
\citep{takase2024spike}. Reinforcement learning introduces its own
instabilities---over-optimization against imperfect rewards
\citep{gao2023scaling}, entropy collapse \citep{cui2025entropy}, and length or
format degeneration \citep{yu2025dapo, liu2025understanding}---each eroding the
very capabilities RL is meant to teach. These are addressed through decoupled
clipping ranges, token-level loss aggregation, and entropy control
\citep{shao2024deepseekmath, guo2025deepseekr1}. Every element of this stack
operates on the gradient update, bounding the effect of a destabilizing step
after it has occurred. None addresses the origin of the instability. We take the
complementary position: localize the cause in the training data and address it at
the source.

\paragraph{Self-Agents for Data Improvement:} Language models have demonstrated a
growing ability to improve their own outputs, opening a path to data repair
without human annotation. Self-Instruct \citep{wang2023selfinstruct} bootstraps
instruction data, Self-Refine \citep{madaan2023selfrefine} revises outputs given
feedback, and Constitutional AI \citep{bai2022constitutional} has models critique
and revise their own generations against stated principles. On-policy
distillation \citep{agarwal2024onpolicy} has a model learn from its own
generations rather than a fixed teacher corpus, and self-distillation
\citep{shenfeld2026sdft} pushes this further, relating the reduced distribution
shift of on-policy updates to reduced forgetting \citep{shenfeld2025razor}. These
self-improvement capabilities have known limits---notably, models struggle to
self-correct reasoning without external signal \citep{huang2024large}.
LLM-as-judge evaluation \citep{zheng2023judging, li2024generation,
kim2024prometheus} and self-rewarding \citep{yuan2024selfrewarding} have
separately become scalable tools for scoring outputs without human reviewers.
These capabilities are typically applied to improve model outputs at inference
time or to generate new training data \citep{xu2024magpie,
burns2023weaktostrong}. We repurpose them for a different object: diagnosing and
rewriting the subset of existing training data that causes optimization
instability. A judge identifies the defect, the base model repairs it, and a
second judge verifies the result---a closed-loop pipeline that removes
instability while preserving the model's distribution.

\paragraph{Data Quality in Post-Training:} Data scale and quality have proven to
be the single strongest lever in model development \citep{deepseek2025v3}, often
outweighing algorithmic improvements at equivalent compute. Standard corpus
pipelines apply heuristic cleaning, deduplication, and learned quality
classifiers \citep{raffel2020exploring, rae2021gopher, soldaini2024dolma}, and
recent work ablates these choices at fixed compute to isolate what actually
matters \citep{penedo2024fineweb, li2024datacomplm}. Data mixing proportions can
themselves be optimized for downstream performance \citep{xia2024sheared,
ye2024datamixing}. Careful curation at smaller scale can also outperform
volume---small instruction-tuning sets selected by model-judged quality
\citep{chen2024alpagasus}, importance resampling \citep{xie2023dsir}, or
complexity and diversity \citep{liu2024deita} match or exceed much larger ones
\citep{zhou2023lima}. Data attribution methods \citep{koh2017understanding,
pruthi2020tracin, park2023trak} take a different approach, tracing model behavior
back to individual training examples to understand what the model learned and
why. Influence functions and their scalable descendants
\citep{ilyas2022datamodels, grosse2023studying} attribute behavior to specific
examples but require per-example gradient computations that remain expensive at
scale. These approaches score examples by a proxy independent of any particular
training run, and therefore cannot distinguish generally poor data from data that
is specifically harmful to a given model's optimization. Our signal is
run-dependent: we identify which examples were present during gradient-norm
spikes, narrowing the audit surface to ${\sim}5\%$ of the corpus and tying the
quality criterion directly to a measured optimization outcome.

\clearpage
\section{Method}
\label{sec:method}

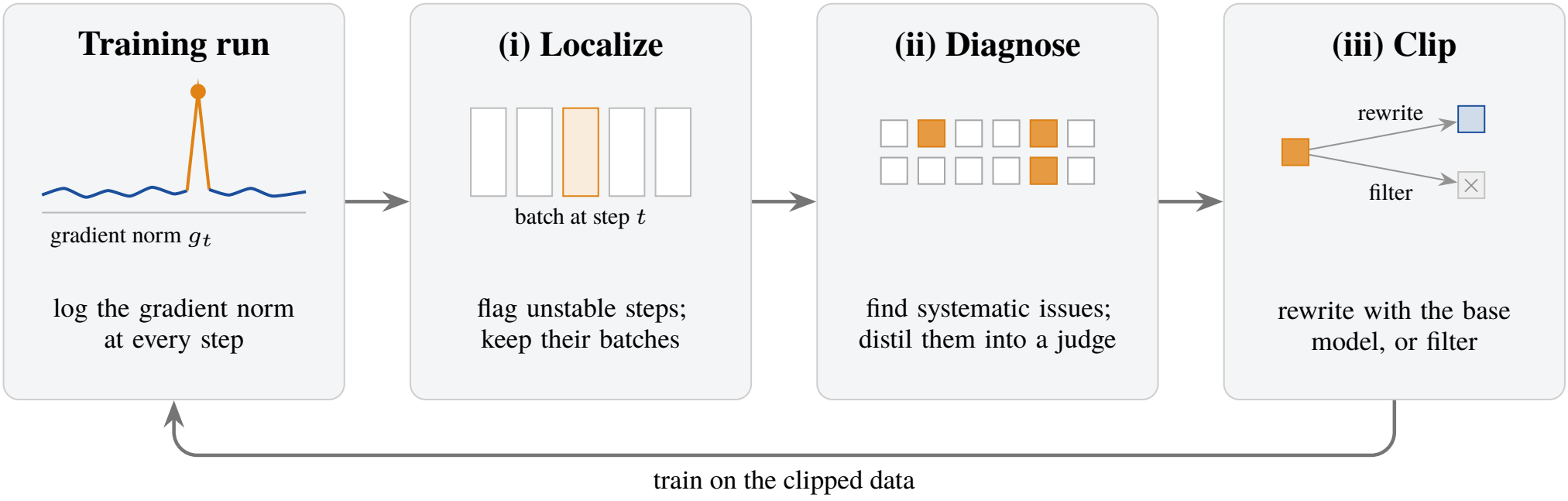
\begin{figure}[h]
\centering
\resizebox{\linewidth}{!}{\definecolor{ccink}{HTML}{3A3A3A}
\definecolor{ccpanel}{HTML}{F4F5F7}
\definecolor{ccaccent}{HTML}{E08214}
\definecolor{ccgood}{HTML}{1B4F9C}
\begin{tikzpicture}[
  font=\footnotesize, >=Stealth,
  panel/.style={draw=ccink!25, fill=ccpanel, rounded corners=4pt, minimum width=31mm,
                minimum height=36mm},
  title/.style={font=\footnotesize\bfseries, text=black, align=center},
  desc/.style={font=\scriptsize, text=black, align=center, text width=31mm},
  flow/.style={->, line width=0.9pt, ccink!70},
  pt/.style={draw=ccink!45, fill=white, minimum size=2.4mm, inner sep=0pt},
  bad/.style={pt, fill=ccaccent!80, draw=ccaccent},
]
\foreach \i/\x in {0/0, 1/37, 2/74, 3/111}
  \node[panel] (P\i) at (\x mm, 0) {};

\node[title] at ([yshift=-4mm]P0.north) {Training run};
\begin{scope}[shift={([xshift=-12mm, yshift=-1mm]P0.center)}]
  \draw[ccink!35] (0,0) -- (24mm,0);
  \draw[ccgood, line width=0.8pt] plot[smooth, tension=0.4] coordinates
    {(0,1.6mm) (2mm,2.2mm) (4mm,1.4mm) (6mm,2.0mm) (8mm,1.5mm) (10mm,2.3mm)
     (12mm,1.7mm) (13.2mm,2.0mm)};
  \draw[ccaccent, line width=0.8pt] (13.2mm,2.0mm) -- (14.2mm,11mm) -- (15.2mm,2.1mm);
  \draw[ccgood, line width=0.8pt] plot[smooth, tension=0.4] coordinates
    {(15.2mm,2.1mm) (17mm,1.6mm) (19mm,2.2mm) (21mm,1.5mm) (24mm,1.9mm)};
  \fill[ccaccent] (14.2mm,11mm) circle (0.7mm);
  \node[font=\tiny, text=black, anchor=west] at (-0.5mm,-2.2mm) {gradient norm $g_t$};
\end{scope}

\node[desc, anchor=south] at ([yshift=3mm]P0.south) {log the gradient norm\\at every step};

\node[title] at ([yshift=-4mm]P1.north) {(i) Localize};
\begin{scope}[shift={([yshift=4.5mm]P1.center)}]
  \foreach \k in {-2,-1,1,2}
    \node[draw=ccink!35, fill=white, minimum width=3.2mm, minimum height=8mm,
          inner sep=0pt] at (\k*4.2mm, 0) {};
  \node[draw=ccaccent, fill=ccaccent!15, minimum width=3.2mm, minimum height=8mm,
        inner sep=0pt] at (0, 0) {};
  \node[font=\tiny, text=black] at (0,-6mm) {batch at step $t$};
\end{scope}
\node[desc, anchor=south] at ([yshift=3mm]P1.south) {flag unstable steps;\\keep their batches};

\node[title] at ([yshift=-4mm]P2.north) {(ii) Diagnose};
\begin{scope}[shift={([yshift=4.5mm]P2.center)}]
  \foreach \r in {0,1} \foreach \c in {0,...,5}
    \node[pt] at (\c*3.4mm-8.5mm, -\r*3.4mm+1.7mm) {};
  \foreach \r/\c in {0/1, 0/4, 1/4}
    \node[bad] at (\c*3.4mm-8.5mm, -\r*3.4mm+1.7mm) {};
\end{scope}
\node[desc, anchor=south] at ([yshift=3mm]P2.south) {find systematic issues;\\distil them into a judge};

\node[title] at ([yshift=-4mm]P3.north) {(iii) Clip};
\begin{scope}[shift={([yshift=4.5mm]P3.center)}]
  \node[bad] (b) at (-9mm, 0) {};
  \node[pt, draw=ccgood, fill=ccgood!20] (rw) at (7mm, 3mm) {};
  \node[pt, draw=ccink!30, fill=ccink!8] (ft) at (7mm,-3mm) {};
  \node[font=\tiny, text=ccink!60] at (ft) {$\times$};
  \draw[->, ccink!55] (b) -- (rw) node[pos=0.55, above, font=\tiny, text=black] {rewrite};
  \draw[->, ccink!55] (b) -- (ft) node[pos=0.55, below, font=\tiny, text=black] {filter};
\end{scope}
\node[desc, anchor=south] at ([yshift=3mm]P3.south) {rewrite with the base\\model, or filter};

\foreach \a/\b in {P0/P1, P1/P2, P2/P3} \draw[flow] (\a.east) -- (\b.west);
\draw[flow, rounded corners=6pt] (P3.south) -- ++(0,-5mm) -| (P0.south)
  node[pos=0.25, below, font=\scriptsize, text=black] {train on the clipped data};
\end{tikzpicture}}
\caption{Overview of content clipping. (i) Steps whose gradient norm falls outside its rolling
distribution are flagged, and the batches behind them are kept. (ii) Agents characterize the data in
those batches, identify systematic issues, and distil them into a judge. (iii) Points the judge flags
are rewritten by the base model where possible and filtered otherwise, and training proceeds on the
clipped data.}
\label{fig:method}
\end{figure}

Our objective is to develop agents to address training stability through data
quality. We present our general framework to implement content clipping in
\S\ref{sec:cc} (Figure~\ref{fig:method}), implementation for supervised fine-tuning \S\ref{sec:cc-sft} and
reinforcement learning \S\ref{sec:cc-rl}.

\subsection{Content Clipping}
\label{sec:cc}

\paragraph{Problem definition:} We post-train a model $\pi_\theta$, initialized from a base model
$\pi_0$, for $T$ optimizer steps. We denote an individual example by $x$, a prompt--response pair in
supervised fine-tuning and a rollout in reinforcement learning, and the batch consumed at step $t$ by
$\mathcal{B}_t$. The optimizer logs the global gradient norm
\begin{equation}
g_t = \big\lVert \nabla_\theta \mathcal{L}(\mathcal{B}_t;\theta_t) \big\rVert_2 .
\label{eq:gradnorm}
\end{equation}
In supervised fine-tuning $\mathcal{B}_t$ is drawn from a fixed corpus $\mathcal{D}$; in reinforcement
learning it consists of rollouts sampled from the current policy $\pi_{\theta_t}$. We seek a clipping
operator $\mathcal{C}$ that modifies only the data behind unstable steps, so that training on
$\mathcal{C}(\mathcal{D})$ yields a less volatile sequence $\{g_t\}$ without discarding useful signal.

Our content clipping algorithm consists of three phases (Figure~\ref{fig:method}). In (i) Instability
Localization, we identify exact batches that have anomalous training behavior,
(ii) Agentic Content Diagnosis, we use agents to categorize issues with batches
corresponding to anomalous training steps, leading to the development of judges
to highlight such systematic patterns and; (iii) Clipping Operators, we leverage
agents to rewrite poor-quality data or simply filter them.

\paragraph{Instability Localization:} As an initialization before our
content-clipping run, we perform a vanilla post-training of our model, the training run shown on the left of Figure~\ref{fig:method}. We log the training dynamics at every step and maintain a rolling window of previous steps to compute running statistics, so that a spike stands out against its own recent history and the batch behind it can be singled out, as in panel (i) of Figure~\ref{fig:method}. We label a step out of distribution when its gradient norm is anomalously large
relative to these statistics. Over a rolling window of the previous $W$ steps,
\begin{equation}
\mu_t=\frac{1}{W}\sum_{s=t-W}^{t-1} g_s, \qquad
\sigma_t^2=\frac{1}{W}\sum_{s=t-W}^{t-1}\left(g_s-\mu_t\right)^2 ,
\label{eq:rolling}
\end{equation}
and the unstable steps and the candidate data behind them are
\begin{equation}
\mathcal{A}=\left\{\, t : g_t > \mu_t+\kappa\,\sigma_t \,\right\}, \qquad
\mathcal{X}=\bigcup_{t\in\mathcal{A}}\mathcal{B}_t .
\label{eq:localize}
\end{equation}
A rolling window matters because gradient norms drift over training, so a fixed global threshold
would over-flag early steps and under-flag late ones. The threshold used in each setting is given in
\S\ref{sec:cc-sft} and \S\ref{sec:cc-rl}.

\paragraph{Agentic Content Diagnosis:} Given batches of data corresponding to unstable training, such as the one isolated in panel (i), we want to pinpoint specific data points that are of poor quality, the highlighted points in panel (ii) of Figure~\ref{fig:method}. As a result, we develop agents to first individually characterize each
data point. Subsequently, we cluster these issues to identify systematic patterns
that are erroneous in the data points. Finally, we develop judge agents using the
systematic issues to identify explicitly erroneous data points in all the
batches. Formally, an expert agent $J_E$ first describes each point in a sample
$\mathcal{S}\subset\mathcal{X}$ against criteria it derives for that point, $d_x=J_E(x)$. A distillation
step then summarizes these descriptions into a compact list of $K$ systematic issues,
\begin{equation}
\Theta=\{\vartheta_1,\dots,\vartheta_K\}=\mathrm{Distill}\big(\{d_x : x\in\mathcal{S}\}\big),
\label{eq:themes}
\end{equation}
and a judge $J(\cdot\,;\Theta)$, prompted with $\Theta$, returns for every candidate the subset of issues
it violates. The flagged set is
\begin{equation}
\mathcal{F}=\left\{\, x\in\mathcal{X} : J(x;\Theta)\neq\varnothing \,\right\}.
\label{eq:flagged}
\end{equation}

\paragraph{Clipping Operators:} Using the judge agents developed in the previous step, we identify specific data points in the training batches and utilize
clipping operators to address this. Inspired by self-distillation, we use agents
based on the base models to rewrite poor-quality data points. In scenarios, where
rewrite is inadequate, we also completely filter out the data points; panel (iii) of Figure~\ref{fig:method} shows these two branches, after which training continues on the clipped data. Writing $\rho(x)$ for the
repaired version of a flagged point, with $\rho(x)=\bot$ when no acceptable repair exists, the clipped
corpus is
\begin{equation}
\mathcal{C}(\mathcal{D})=\left(\mathcal{D}\setminus\mathcal{F}\right)\ \cup\
\left\{\, \rho(x) : x\in\mathcal{F},\ \rho(x)\neq\bot \,\right\},
\label{eq:clip}
\end{equation}
and pure filtering is the special case $\rho\equiv\bot$.

\subsection{Content Clipping implementation for Supervised Fine Tuning}
\label{sec:cc-sft}

In the fine-tuning phase of post-training, data typically originates from expert
annotations and synthetic generations of expert models. After training a vanilla
SFT run, we identify unstable training steps where the gradient norm exceeds the
sum of rolling mean and 3 X rolling standard deviation. We utilize a fast expert
model to perform agentic content diagnosis to identify systematic issues and
develop a judge to pinpoint poor-quality data points. Using our base model as an
agent, we rewrite the erroneous data points. In the first attempt, all erroneous
data points are rewritten by the base model. On finding errors, these rewrites
are minimally edited by the judge model. After which, remaining erroneous data
points are filtered. In terms of Equation~\eqref{eq:localize}, we use $W=128$ and $\kappa=3$. For a
flagged point $x$ with violated issues $v=J(x;\Theta)$, the base model proposes a rewrite
$\tilde{x}=\pi_0(x,v)$ conditioned on the diagnosis. A quality judge $Q$ either accepts it or returns an
objection $q$, and a rejected rewrite receives one minimal-edit pass $\hat{x}=J_E(x,\tilde{x},q)$ by the
judge model, so that the repair in Equation~\eqref{eq:clip} is
\begin{equation}
\rho(x)=
\begin{cases}
\tilde{x} & \text{if } Q(x,\tilde{x})=\textsc{good},\\
\hat{x} & \text{else if } Q(x,\hat{x})=\textsc{good},\\
\bot & \text{otherwise.}
\end{cases}
\label{eq:rewrite}
\end{equation}

\subsection{Content Clipping implementation for Reinforcement Learning}
\label{sec:cc-rl}

In the reinforcement learning phase of post-training, data is generated on-line
by the model being trained. As the model being trained, is learning to get better
at the task, it is inherently erroneous and this does not indicate poor quality.
As a result, unlike supervised fine-tuning, we perform content diagnosis in a
cross-sectional manner, to identify exceptionally erroneous data points during
training. After instability localization, where steps with gradient norms 3X the
rolling means of their neighbours are identified, we compare the data of those
steps with previous neighbours. Specifically, in our cross-sectional agentic
content quality diagnosis we first use the dirichlet process
\citep{monroe2008fightin} to identify phrases that are present in model
generations in anomalous batches versus neighbouring normal batches. The content
self-agents, then tag each of these phrases as being erroneous and then develop a
judge agent to identify such systematic patterns. Since the data is already
generated online, we simply filter out erroneously judged data points. Here the rule in Equation~\eqref{eq:localize} becomes $g_t>\tau$ for a fixed gradient-norm threshold $\tau$. For an unstable step $t$, let
$y^{s}_w$ and $y^{c}_w$ count n-gram $w$ in the completions of step $t$ and of its calm neighbours, with
totals $n^{s}$ and $n^{c}$. Following \citet{monroe2008fightin}, we score each n-gram by its log-odds
ratio under an informative Dirichlet prior with pseudo-counts $\alpha_w$ and $\alpha_0=\sum_w\alpha_w$,
\begin{equation}
\delta_w=\log\frac{y^{s}_w+\alpha_w}{n^{s}+\alpha_0-y^{s}_w-\alpha_w}
-\log\frac{y^{c}_w+\alpha_w}{n^{c}+\alpha_0-y^{c}_w-\alpha_w},
\qquad
z_w=\frac{\delta_w}{\sqrt{\frac{1}{y^{s}_w+\alpha_w}+\frac{1}{y^{c}_w+\alpha_w}}},
\label{eq:logodds}
\end{equation}
and pass the most over-represented n-grams, those with the largest $z_w$, to the self-agents that label
them and write the judge. Because the rollouts are already generated, clipping reduces to a mask on
the policy update. With $G$ rollouts $\{r_i\}_{i=1}^{G}$ per prompt, rewards $R_i$, and group-normalized
advantages $\hat{A}_i=(R_i-\mathrm{mean}_j R_j)/\mathrm{std}_j R_j$, the judge sets
$m_i=\mathbb{1}\left[J(r_i)=\text{keep}\right]$, and the GRPO objective \citep{shao2024deepseekmath},
omitting any KL regularizer, becomes
\begin{equation}
\mathcal{L}(\theta)=-\frac{1}{\sum_{i} m_i\,|r_i|}\sum_{i=1}^{G} m_i\sum_{k=1}^{|r_i|}
\min\!\Big(\eta_{i,k}\hat{A}_i,\ \mathrm{clip}\left(\eta_{i,k},1-\epsilon,1+\epsilon\right)\hat{A}_i\Big),
\label{eq:maskedgrpo}
\end{equation}
where $\eta_{i,k}$ is the importance ratio of token $k$ of rollout $r_i$. Advantages are computed over
the full group before masking, so a filtered rollout still contributes to the baseline of those that
remain.

\section{Experimental Setup}
\label{sec:setup}

In order to comprehensively study the impact of our content clipping algorithm,
we evaluate post-training on publicly available pre-trained checkpoints on both
supervised fine-tuning and reinforcement learning using publicly available
training datasets.

\paragraph{Model:} Throughout all our experiments, we train on Qwen3.5-9B-Base \citep{qwen35_9b_base} a
dense 9-billion-parameter language model. This model is also utilized as data
rewriting self-agents for supervised fine-tuning and content diagnosis. For
supervised fine-tuning, we leverage Qwen3.5-397B-A17B \citep{qwen35_397b} as our expert model.

\paragraph{Datasets:} We use the following publicly available datasets from Olmo3
\citep{olmo3} to demonstrate our method's applicability in supervised fine-tuning
and reinforcement learning.

\textit{Supervised Fine Tuning} We utilize Olmo3's post-training mixture combining
Dolci-Think-SFT \citep{olmo3} and Dolci-Instruct-SFT \citep{olmo3}, for a total of
4.5 million examples.

\textit{Reinforcement Learning} We utilize Olmo3's reinforcement learning training
mixture, Dolci-Think-RL \citep{olmo3} and collect 30,180 Math training instances.

\paragraph{Evaluation:} We use the following publicly available datasets to
measure our method's efficacy.

\textit{Supervised Fine Tuning}: We evaluate on a variety of domains across Math,
Science, Coding, Instruction Following and Planning. All conditions use single
decode.

\textit{Continual Training}: We take each SFT checkpoint and continually fine-tune
it on a held-out scientific domain following the Science Q\&A setup of
\citet{shenfeld2026sdft}, namely the Chemistry L-3 subset of SciKnowEval
\citep{feng2024sciknoweval}. We report multiple-choice accuracy at steps 0 and 1.

\textit{Reinforcement Learning}: We evaluate on Omega \citep{sun2025omega}, AIME
2024 \citep{balunovic2025matharena}, and AIME 2025 \citep{balunovic2025matharena}.

\section{Results}
\label{sec:results}

To comprehensively study the effect of our Content Clipping method, we report
results on our supervised fine-tuning and reinforcement learning experiments.

\subsection{Supervised Fine Tuning}
\label{sec:results-sft}

We study the fine-tuning of Qwen3.5-9B-Base on 4.5 million Dolci-Think and
Docli-Instruct data points. In the vanilla fine-tuning run, trained once with a
batch size of 128, we localize 1718 instability steps. From these batches, we are
able to collect 220K data points for content diagnosis. Roughly 48K of the data
points are diagnosed to be erroneous. Following our two stage clipping operations
where 45\% of the data points are correctly rewritten and a further 45\% of the
content rewrites are correctly fixed by the expert model, needing us to drop a
10\% data points.

\paragraph{Training Stability:} Our content-clipped model leads to increased
training stability. Specifically, compared to the vanilla run (Table~\ref{tab:sft-stability}), the mean gradient
norm comes down by 11.3\%, the 95th percentile gradient norm by 22.6\%, rolling
coefficient of variation by 21.6\%. This result demonstrates our hypothesis that
even a small modification to modify poor-quality training data leads to
significant improvements in training stability.

\begin{table}[t]
\caption{Training stability and downstream performance in supervised fine-tuning. The first five
rows give the relative change of the content-clipped run against the vanilla run on the same corpus,
where negative is better; the first two describe the level and tail of the gradient-norm
distribution and the next three its dispersion. The last row gives the average downstream accuracy
over AIME, HMMT-F, HMMT-D, and IMO \citep{balunovic2025matharena}, GPQA \citep{rein2024gpqa}, and
competition-level programming \citep{quan2025codeelo}, where higher is better. Single run per
arm.}
\label{tab:sft-stability}
\centering
\begin{tabular}{lc}
\toprule
Metric ($\Delta$ vs.\ vanilla) & Content-clipped \\
\midrule
Mean gradient norm                  & $-11.3\%$ \\
95th-percentile gradient norm       & $-22.6\%$ \\
Rolling coefficient of variation    & $-21.6\%$ \\
Interquartile range                 & $-26.0\%$ \\
Spike count ($>3\times$ mean)       & $-25.4\%$ \\
\midrule
Downstream performance average      & $45.8 \rightarrow 47.4$ ($+1.6$) \\
\bottomrule
\end{tabular}
\end{table}

\paragraph{Content Clipping Analysis:} The categories of errors we are able to
identify fall into four dominant families (Table~\ref{tab:sft-families}) of factuality errors, logical errors,
faulty mathematical reasoning, and instruction following violations. This is a
critical analysis as we are able to highlight systematic and significant (more
than 40,000) instances of published training data being erroneous.

\begin{table}[t]
\caption{Error families among the 48,318 SFT points our judge flags, out of 222,653 candidates
drawn from the batches behind unstable steps. Each flag names one or more of the systematic issues
distilled in diagnosis; we group those issues into the four families named in the text (top) and the remaining, smaller
families (bottom). A point can fall into several families, so shares sum to more than 100\%.}
\label{tab:sft-families}
\centering
\small
\begin{tabular}{lrrl}
\toprule
Family & Points & Share & Most frequent issue \\
\midrule
Logical errors                   & 25{,}072 & 51.9\% & reasoning contradicts the final answer \\
Factuality errors                & 12{,}277 & 25.4\% & incorrect or hallucinated facts \\
Faulty mathematical reasoning    & 11{,}951 & 24.7\% & definitive answer to an impossible problem \\
Instruction-following violations &  1{,}792 &  3.7\% & response language differs from the query \\
\midrule
Duplicated or malformed answers  &  4{,}113 &  8.5\% & repeated final-answer blocks \\
Verbose or repetitive reasoning  &  3{,}207 &  6.6\% & circular or looping chains of thought \\
Code errors                      &  2{,}550 &  5.3\% & incorrect API usage \\
Truncated responses              &  2{,}135 &  4.4\% & incomplete multi-part answers \\
Non-English language quality     &    619 &  1.3\% & ungrammatical non-English text \\
Unwarranted hedging or context   &    618 &  1.3\% & hedging on objective questions \\
\bottomrule
\end{tabular}
\end{table}

\paragraph{Downstream Performance:} We investigate the impact of improved training
stability on model performance. We approach this by measuring model performance
across a long list of public eval benchmarks covering a variety of domains such
as Math, Science, Coding, Instruction Following and Planning. As reported in
Table~\ref{tab:sft-stability}, content clipping raises average downstream accuracy from 45.8\% to 47.4\%.
\paragraph{Continual Learning:} In order to understand the role of more stable
training, we investigate model performance beyond vanilla evaluation.
Specifically, we study the impact of continual learning on the Chemistry L-3
subset of SciKnowEval (Table~\ref{tab:continual}). We find that while the content clipping trained model is
performing better (30.4\% vs.\ 24.7\%), starting 5.7\% higher before any domain
training. Even after in domain training, the improvements still exist (68.0\%
vs.\ 65.9\%), ahead by 2.1\% after one epoch. Thus, demonstrating that more
stable training doesn't just lead to improved immediate performance but also
allows for better training moving forward, indicating a very strong longer term
impact.

\begin{table}[t]
\caption{Continual fine-tuning on a held-out scientific domain, the Chemistry L-3 subset of
SciKnowEval \citep{feng2024sciknoweval}, following the Science Q\&A setup of
\citet{shenfeld2026sdft}. Multiple-choice accuracy (\%) before any domain training (zero-shot) and
after training on the domain (full training).}
\label{tab:continual}
\centering
\begin{tabular}{lcc}
\toprule
Starting checkpoint & Zero-shot & Full training \\
\midrule
Vanilla SFT         & 24.7 & 65.9 \\
Content-clipped SFT & \textbf{30.4} & \textbf{68.0} \\
\bottomrule
\end{tabular}
\end{table}

\subsection{Reinforcement Learning}
\label{sec:results-rl}

In order to highlight the generalizability of our content clipping method, we
report results of reinforcement learning on Qwen3.5-9B-Base on 30,180 Math
training instances. In the vanilla training run, we train for 5 epochs, with a
batch size of 1024 and rollout size of 16 per prompt (64 unique prompts per
optimizer step). We localize instability in 455 steps (15.4\% of the run, defined
as gradient norm exceeding 0.5). Developing a self-agent judge that captures the degenerate patterns found in the rollouts behind these steps to filter poor samples, we execute our clipping operator. This leads to a 13.4\% drop in data from the GRPO buffer.

\paragraph{Training Stability:} We study the impact of our content clipping
algorithm on a volatile reinforcement learning training problem's training
stability. Our content-clipped reinforcement learning algorithm leads to
drastically increased training stability (Figure~\ref{fig:intro}). The mean gradient norm is reduced by
76.7\% ($0.254 \rightarrow 0.059$), the 95th percentile gradient norm by 87.5\%
($0.624 \rightarrow 0.078$), and the rolling coefficient of variation by 27.4\%.
Furthermore, the vanilla run exhibits catastrophic instability: KL divergence
reaches 146.8, entropy spikes to 4.4, and mean reward declines from 0.690 (steps
500--1500) to 0.580 (final 100 steps), indicating policy collapse. In contrast,
the content-clipped run maintains stable KL (0.010), entropy (0.30), and reward
that rises monotonically to 0.886. The number of gradient norm spike events
($>2\times$ mean) drops from 128 (5.5\%) to 14 (0.6\%).

\paragraph{Downstream Performance:} In order to measure how well the content
clipped model performs on downstream tasks, we compare accuracy on AIME 2024,
AIME 2025, and Omega. On AIME 2024, the content-clipped model achieves 82.3\%
compared to 64.6\% for the vanilla run---an improvement of +17.7\%. On AIME 2025, we observe an even
larger gain: 78.7\% vs.\ 56.0\%, an improvement of +22.6\%. On Omega, the content-clipped model scores 73.2\%
compared to 65.3\% for the vanilla run (+7.9\%). Results are reported in Table~\ref{tab:rl-downstream}.

\begin{table}[t]
\caption{Downstream mathematical reasoning after reinforcement learning (accuracy, \%). Accuracy is
the mean over 32 samples per problem for AIME 2024 and AIME 2025 \citep{balunovic2025matharena} and
over one sample per problem for Omega \citep{sun2025omega}.}
\label{tab:rl-downstream}
\centering
\small
\begin{tabular}{lcc}
\toprule
Benchmark & Vanilla & Content-clipped \\
\midrule
AIME 2024 & 64.6 & \textbf{82.3} \\
AIME 2025 & 56.0 & \textbf{78.7} \\
Omega     & 65.3 & \textbf{73.2} \\
\bottomrule
\end{tabular}
\end{table}

\paragraph{Baseline performance where the content clipping agent is developed on samples
from the model only:} As a baseline, we apply SFT-style content clipping and train a corresponding RL model, building the judge only from the base model's own samples. To isolate the additional value of the RL-style content clipping that leverages on-policy
information, we compare it against our judge, which answers an open question about each rollout
and sees few-shot examples taken from real RL rollouts. Looking at the error scenarios, the SFT-style judge describes the failures
of base-model samples, mostly incomplete sentences, rather than the degeneracies that RL creates.
Model training reflects this gap: our run reaches higher reward (0.819 vs.\ 0.796 averaged over steps 0--2320, and 0.886
vs.\ 0.841 over the last 100 steps) and a lower, tighter gradient norm (mean 0.059 vs.\ 0.070,
maximum 0.36 vs.\ 0.85).
The SFT content clipping agent recovers
almost all the gain over the vanilla run; however, ours is still significantly higher on Omega
($+1.01\%$, $p<0.001$), where it leads at every checkpoint (Table~\ref{tab:rl-ablation}).

\begin{table}[t]
\caption{RL-style against SFT-style content clipping after reinforcement learning. Differences in
accuracy (\%, RL-style minus SFT-style) are pooled over checkpoints at steps 2160, 2240,
and 2320, with 95\% confidence intervals.}
\label{tab:rl-ablation}
\centering
\small
\begin{tabular}{lrcc}
\toprule
Benchmark & $\Delta$ (RL-style $-$ SFT-style) & 95\% CI & $p$ \\
\midrule
Omega (9,715 problems) & $+1.01$ & $[+0.60, +1.44]$ & $<0.001$ \\
AIME 2025              & $+2.26$ & $[-1.15, +5.94]$ & $0.11$ \\
AIME 2024              & $-0.31$ & $[-5.07, +3.96]$ & $0.54$ \\
\bottomrule
\end{tabular}
\end{table}

\section{Conclusion}
\label{sec:conclusion}

In this paper, we propose content clipping, an approach to localize and correct training
instability owing to data quality. We express the relationship between a model's training dynamics
and its data through out-of-distribution gradient-norm spikes, and introduce self-agents that distil
systematic data-quality issues from the batches behind these spikes into a judge, whose flagged
examples are rewritten or filtered. Experimental results on supervised fine-tuning and reinforcement
learning demonstrate that our approach consistently stabilizes training, improves downstream
performance, and robustly handles policy collapse during reinforcement learning. The effectiveness of
our approach suggests its potential application to a broader range of post-training settings, such
as preference optimization and multi-turn agentic training, where data is abundant but its quality
is hard to audit.

\bibliography{references}

\begin{thebibliography}{58}
\providecommand{\natexlab}[1]{#1}
\providecommand{\url}[1]{\texttt{#1}}
\expandafter\ifx\csname urlstyle\endcsname\relax
  \providecommand{\doi}[1]{doi: #1}\else
  \providecommand{\doi}{doi: \begingroup \urlstyle{rm}\Url}\fi

\bibitem[Agarwal et~al.(2024)Agarwal, Vieillard, Zhou, Stanczyk, Ramos, Geist,
  and Bachem]{agarwal2024onpolicy}
Rishabh Agarwal, Nino Vieillard, Yongchao Zhou, Piotr Stanczyk, Sabela Ramos,
  Matthieu Geist, and Olivier Bachem.
\newblock On-policy distillation of language models: Learning from
  self-generated mistakes.
\newblock In \emph{International Conference on Learning Representations
  (ICLR)}, 2024.

\bibitem[Bai et~al.(2022)Bai, Kadavath, Kundu, et~al.]{bai2022constitutional}
Yuntao Bai, Saurav Kadavath, Sandipan Kundu, et~al.
\newblock Constitutional {AI}: Harmlessness from {AI} feedback.
\newblock \emph{arXiv preprint arXiv:2212.08073}, 2022.

\bibitem[Balunovi{\'c} et~al.(2025)Balunovi{\'c}, Dekoninck, Petrov,
  Jovanovi{\'c}, and Vechev]{balunovic2025matharena}
Mislav Balunovi{\'c}, Jasper Dekoninck, Ivo Petrov, Nikola Jovanovi{\'c}, and
  Martin Vechev.
\newblock {MathArena}: Evaluating {LLMs} on uncontaminated math competitions.
\newblock \emph{arXiv preprint arXiv:2505.23281}, 2025.

\bibitem[Burns et~al.(2023)Burns, Izmailov, Kirchner,
  et~al.]{burns2023weaktostrong}
Collin Burns, Pavel Izmailov, Jan~Hendrik Kirchner, et~al.
\newblock Weak-to-strong generalization: Eliciting strong capabilities with
  weak supervision.
\newblock \emph{arXiv preprint arXiv:2312.09390}, 2023.

\bibitem[Chen et~al.(2024)Chen, Li, Yan, et~al.]{chen2024alpagasus}
Lichang Chen, Shiyang Li, Jun Yan, et~al.
\newblock {AlpaGasus}: Training a better {Alpaca} with fewer data.
\newblock In \emph{International Conference on Learning Representations
  (ICLR)}, 2024.

\bibitem[Chowdhery et~al.(2023)Chowdhery, Narang, Devlin,
  et~al.]{chowdhery2023palm}
Aakanksha Chowdhery, Sharan Narang, Jacob Devlin, et~al.
\newblock {PaLM}: Scaling language modeling with pathways.
\newblock \emph{Journal of Machine Learning Research}, 24\penalty0
  (240):\penalty0 1--113, 2023.

\bibitem[Cohen et~al.(2021)Cohen, Kaur, Li, Kolter, and
  Talwalkar]{cohen2021gradient}
Jeremy~M. Cohen, Simran Kaur, Yuanzhi Li, J.~Zico Kolter, and Ameet Talwalkar.
\newblock Gradient descent on neural networks typically occurs at the edge of
  stability.
\newblock In \emph{International Conference on Learning Representations
  (ICLR)}, 2021.

\bibitem[Crawshaw et~al.(2022)Crawshaw, Liu, Orabona, Zhang, and
  Zhuang]{crawshaw2022robustness}
Michael Crawshaw, Mingrui Liu, Francesco Orabona, Wei Zhang, and Zhenxun
  Zhuang.
\newblock Robustness to unbounded smoothness of generalized {SignSGD}.
\newblock In \emph{Advances in Neural Information Processing Systems
  (NeurIPS)}, 2022.

\bibitem[Cui et~al.(2025)Cui, Zhang, Chen, et~al.]{cui2025entropy}
Ganqu Cui, Yuchen Zhang, Jiacheng Chen, et~al.
\newblock The entropy mechanism of reinforcement learning for reasoning
  language models.
\newblock \emph{arXiv preprint arXiv:2505.22617}, 2025.

\bibitem[{DeepSeek-AI}(2024)]{deepseek2025v3}
{DeepSeek-AI}.
\newblock {DeepSeek-V3} technical report.
\newblock \emph{arXiv preprint arXiv:2412.19437}, 2024.

\bibitem[Feng et~al.(2024)Feng, Shen, Wang, Zhuang, Tang, and
  Zhang]{feng2024sciknoweval}
Kehua Feng, Xinyi Shen, Weijie Wang, Xiang Zhuang, Yuqi Tang, and Qiang Zhang.
\newblock {SciKnowEval}: Evaluating multi-level scientific knowledge of large
  language models.
\newblock \emph{arXiv preprint arXiv:2406.09098}, 2024.

\bibitem[Gao et~al.(2023)Gao, Schulman, and Hilton]{gao2023scaling}
Leo Gao, John Schulman, and Jacob Hilton.
\newblock Scaling laws for reward model overoptimization.
\newblock In \emph{International Conference on Machine Learning (ICML)}, 2023.

\bibitem[{Gemini Team}(2023)]{team2024gemini}
{Gemini Team}.
\newblock Gemini: A family of highly capable multimodal models.
\newblock \emph{arXiv preprint arXiv:2312.11805}, 2023.

\bibitem[Gilmer et~al.(2022)Gilmer, Ghorbani, Garg, et~al.]{gilmer2023loss}
Justin Gilmer, Behrooz Ghorbani, Ankush Garg, et~al.
\newblock A loss curvature perspective on training instability in deep
  learning.
\newblock In \emph{International Conference on Learning Representations
  (ICLR)}, 2022.

\bibitem[Grosse et~al.(2023)Grosse, Bae, Anil, et~al.]{grosse2023studying}
Roger Grosse, Juhan Bae, Cem Anil, et~al.
\newblock Studying large language model generalization with influence
  functions.
\newblock \emph{arXiv preprint arXiv:2308.03296}, 2023.

\bibitem[Guo et~al.(2025)Guo, Yang, Zhang, et~al.]{guo2025deepseekr1}
Daya Guo, Dejian Yang, Haowei Zhang, et~al.
\newblock {DeepSeek-R1}: Incentivizing reasoning capability in {LLMs} via
  reinforcement learning.
\newblock \emph{Nature}, 2025.

\bibitem[Huang et~al.(2024)Huang, Chen, Mishra, et~al.]{huang2024large}
Jie Huang, Xinyun Chen, Swaroop Mishra, et~al.
\newblock Large language models cannot self-correct reasoning yet.
\newblock In \emph{International Conference on Learning Representations
  (ICLR)}, 2024.

\bibitem[Ilyas et~al.(2022)Ilyas, Park, Engstrom, Leclerc, and
  Madry]{ilyas2022datamodels}
Andrew Ilyas, Sung~Min Park, Logan Engstrom, Guillaume Leclerc, and Aleksander
  Madry.
\newblock Datamodels: Predicting predictions from training data.
\newblock In \emph{International Conference on Machine Learning (ICML)}, 2022.

\bibitem[Kim et~al.(2024)Kim, Shin, Cho, et~al.]{kim2024prometheus}
Seungone Kim, Jamin Shin, Yejin Cho, et~al.
\newblock Prometheus: Inducing fine-grained evaluation capability in language
  models.
\newblock In \emph{International Conference on Learning Representations
  (ICLR)}, 2024.

\bibitem[Koh \& Liang(2017)Koh and Liang]{koh2017understanding}
Pang~Wei Koh and Percy Liang.
\newblock Understanding black-box predictions via influence functions.
\newblock In \emph{International Conference on Machine Learning (ICML)}, 2017.

\bibitem[Li et~al.(2024{\natexlab{a}})Li, Jiang, Huang,
  et~al.]{li2024generation}
Dawei Li, Bohan Jiang, Liangjie Huang, et~al.
\newblock From generation to judgment: Opportunities and challenges of
  {LLM}-as-a-judge.
\newblock \emph{arXiv preprint arXiv:2411.16594}, 2024{\natexlab{a}}.

\bibitem[Li et~al.(2024{\natexlab{b}})Li, Fang, Smyrnis,
  et~al.]{li2024datacomplm}
Jeffrey Li, Alex Fang, Georgios Smyrnis, et~al.
\newblock {DataComp-LM}: In search of the next generation of training sets for
  language models.
\newblock In \emph{Advances in Neural Information Processing Systems
  (NeurIPS)}, 2024{\natexlab{b}}.

\bibitem[Liu et~al.(2024)Liu, Zeng, He, Jiang, and He]{liu2024deita}
Wei Liu, Weihao Zeng, Keqing He, Yong Jiang, and Junxian He.
\newblock What makes good data for alignment? a comprehensive study of
  automatic data selection in instruction tuning.
\newblock In \emph{International Conference on Learning Representations
  (ICLR)}, 2024.

\bibitem[Liu et~al.(2025)Liu, Chen, Li, et~al.]{liu2025understanding}
Zichen Liu, Changyu Chen, Wenjun Li, et~al.
\newblock Understanding {R1-Zero}-like training: A critical perspective.
\newblock \emph{arXiv preprint arXiv:2503.20783}, 2025.

\bibitem[Madaan et~al.(2023)Madaan, Tandon, Gupta,
  et~al.]{madaan2023selfrefine}
Aman Madaan, Niket Tandon, Prakhar Gupta, et~al.
\newblock {Self-Refine}: Iterative refinement with self-feedback.
\newblock In \emph{Advances in Neural Information Processing Systems
  (NeurIPS)}, 2023.

\bibitem[Molybog et~al.(2023)Molybog, Albert, Chen, et~al.]{molybog2023theory}
Igor Molybog, Peter Albert, Moya Chen, et~al.
\newblock A theory on {Adam} instability in large-scale machine learning.
\newblock \emph{arXiv preprint arXiv:2304.09871}, 2023.

\bibitem[Monroe et~al.(2008)Monroe, Colaresi, and Quinn]{monroe2008fightin}
Burt~L. Monroe, Michael~P. Colaresi, and Kevin~M. Quinn.
\newblock Fightin' words: Lexical feature selection and evaluation for
  identifying the content of political conflict.
\newblock \emph{Political Analysis}, 16\penalty0 (4):\penalty0 372--403, 2008.

\bibitem[Park et~al.(2023)Park, Georgiev, Ilyas, Leclerc, and
  Madry]{park2023trak}
Sung~Min Park, Kristian Georgiev, Andrew Ilyas, Guillaume Leclerc, and
  Aleksander Madry.
\newblock {TRAK}: Attributing model behavior at scale.
\newblock In \emph{International Conference on Machine Learning (ICML)}, 2023.

\bibitem[Pascanu et~al.(2013)Pascanu, Mikolov, and
  Bengio]{pascanu2013difficulty}
Razvan Pascanu, Tomas Mikolov, and Yoshua Bengio.
\newblock On the difficulty of training recurrent neural networks.
\newblock In \emph{International Conference on Machine Learning (ICML)}, 2013.

\bibitem[Penedo et~al.(2024)Penedo, Kydl{\'i}{\v{c}}ek, Ben~Allal,
  et~al.]{penedo2024fineweb}
Guilherme Penedo, Hynek Kydl{\'i}{\v{c}}ek, Loubna Ben~Allal, et~al.
\newblock The {FineWeb} datasets: Decanting the web for the finest text data at
  scale.
\newblock In \emph{Advances in Neural Information Processing Systems
  (NeurIPS)}, 2024.

\bibitem[Pruthi et~al.(2020)Pruthi, Liu, Kale, and
  Sundararajan]{pruthi2020tracin}
Garima Pruthi, Frederick Liu, Satyen Kale, and Mukund Sundararajan.
\newblock Estimating training data influence by tracing gradient descent.
\newblock In \emph{Advances in Neural Information Processing Systems
  (NeurIPS)}, 2020.

\bibitem[Quan et~al.(2025)Quan, Yang, Yu, Zheng, Liu, et~al.]{quan2025codeelo}
Shanghaoran Quan, Jiaxi Yang, Bowen Yu, Bo~Zheng, Dayiheng Liu, et~al.
\newblock {CodeElo}: Benchmarking competition-level code generation of {LLMs}
  with human-comparable {Elo} ratings.
\newblock \emph{arXiv preprint arXiv:2501.01257}, 2025.

\bibitem[{Qwen Team}(2026{\natexlab{a}})]{qwen35_397b}
{Qwen Team}.
\newblock {Qwen3.5-397B-A17B}.
\newblock \url{https://huggingface.co/Qwen/Qwen3.5-397B-A17B},
  2026{\natexlab{a}}.
\newblock Model release, February 2026.

\bibitem[{Qwen Team}(2026{\natexlab{b}})]{qwen35_9b_base}
{Qwen Team}.
\newblock {Qwen3.5-9B-Base}.
\newblock \url{https://huggingface.co/Qwen/Qwen3.5-9B-Base},
  2026{\natexlab{b}}.
\newblock Model release, February 2026.

\bibitem[Rae et~al.(2021)Rae, Borgeaud, Cai, et~al.]{rae2021gopher}
Jack~W. Rae, Sebastian Borgeaud, Trevor Cai, et~al.
\newblock Scaling language models: Methods, analysis and insights from training
  {Gopher}.
\newblock \emph{arXiv preprint arXiv:2112.11446}, 2021.

\bibitem[Raffel et~al.(2020)Raffel, Shazeer, Roberts,
  et~al.]{raffel2020exploring}
Colin Raffel, Noam Shazeer, Adam Roberts, et~al.
\newblock Exploring the limits of transfer learning with a unified text-to-text
  transformer.
\newblock \emph{Journal of Machine Learning Research}, 21\penalty0
  (140):\penalty0 1--67, 2020.

\bibitem[Rein et~al.(2024)Rein, Hou, Stickland, et~al.]{rein2024gpqa}
David Rein, Betty~Li Hou, Asa~Cooper Stickland, et~al.
\newblock {GPQA}: A graduate-level {Google}-proof {Q\&A} benchmark.
\newblock In \emph{Conference on Language Modeling (COLM)}, 2024.

\bibitem[Shao et~al.(2024)Shao, Wang, Zhu, Xu, et~al.]{shao2024deepseekmath}
Zhihong Shao, Peiyi Wang, Qihao Zhu, Runxin Xu, et~al.
\newblock {DeepSeekMath}: Pushing the limits of mathematical reasoning in open
  language models.
\newblock \emph{arXiv preprint arXiv:2402.03300}, 2024.

\bibitem[Shenfeld et~al.(2025)Shenfeld, Pari, and Agrawal]{shenfeld2025razor}
Idan Shenfeld, Jyothish Pari, and Pulkit Agrawal.
\newblock {RL}'s razor: Why online reinforcement learning forgets less.
\newblock \emph{arXiv preprint arXiv:2509.04259}, 2025.

\bibitem[Shenfeld et~al.(2026)Shenfeld, Damani, H{\"u}botter, and
  Agrawal]{shenfeld2026sdft}
Idan Shenfeld, Mehul Damani, Jonas H{\"u}botter, and Pulkit Agrawal.
\newblock Self-distillation enables continual learning.
\newblock \emph{arXiv preprint arXiv:2601.19897}, 2026.

\bibitem[Soldaini et~al.(2024)Soldaini, Kinney, Bhagia,
  et~al.]{soldaini2024dolma}
Luca Soldaini, Rodney Kinney, Akshita Bhagia, et~al.
\newblock Dolma: An open corpus of three trillion tokens for language model
  pretraining research.
\newblock In \emph{Annual Meeting of the Association for Computational
  Linguistics (ACL)}, 2024.

\bibitem[Sun et~al.(2025)Sun, Hu, Zhou, et~al.]{sun2025omega}
Yiyou Sun, Shawn Hu, Georgia Zhou, et~al.
\newblock {OMEGA}: Can {LLMs} reason outside the box in math? evaluating
  exploratory, compositional, and transformative generalization.
\newblock \emph{arXiv preprint arXiv:2506.18880}, 2025.

\bibitem[Takase et~al.(2024)Takase, Kiyono, Kobayashi, and
  Suzuki]{takase2024spike}
Sho Takase, Shun Kiyono, Sosuke Kobayashi, and Jun Suzuki.
\newblock Spike no more: Stabilizing the pre-training of large language models.
\newblock \emph{arXiv preprint arXiv:2312.16903}, 2024.

\bibitem[{Team Olmo}(2025)]{olmo3}
{Team Olmo}.
\newblock Olmo 3.
\newblock \emph{arXiv preprint arXiv:2512.13961}, 2025.

\bibitem[Touvron et~al.(2023)Touvron, Lavril, Izacard,
  et~al.]{touvron2023llama}
Hugo Touvron, Thibaut Lavril, Gautier Izacard, et~al.
\newblock {LLaMA}: Open and efficient foundation language models.
\newblock \emph{arXiv preprint arXiv:2302.13971}, 2023.

\bibitem[Wang et~al.(2023)Wang, Kordi, Mishra, et~al.]{wang2023selfinstruct}
Yizhong Wang, Yeganeh Kordi, Swaroop Mishra, et~al.
\newblock {Self-Instruct}: Aligning language models with self-generated
  instructions.
\newblock In \emph{Annual Meeting of the Association for Computational
  Linguistics (ACL)}, 2023.

\bibitem[Wortsman et~al.(2024)Wortsman, Liu, Xiao, Everett,
  et~al.]{wortsman2024smallscale}
Mitchell Wortsman, Peter~J. Liu, Lechao Xiao, Katie Everett, et~al.
\newblock Small-scale proxies for large-scale transformer training
  instabilities.
\newblock In \emph{International Conference on Learning Representations
  (ICLR)}, 2024.

\bibitem[Xia et~al.(2024)Xia, Gao, Zeng, and Chen]{xia2024sheared}
Mengzhou Xia, Tianyu Gao, Zhiyuan Zeng, and Danqi Chen.
\newblock Sheared {LLaMA}: Accelerating language model pre-training via
  structured pruning.
\newblock In \emph{International Conference on Learning Representations
  (ICLR)}, 2024.

\bibitem[Xie et~al.(2023)Xie, Santurkar, Ma, and Liang]{xie2023dsir}
Sang~Michael Xie, Shibani Santurkar, Tengyu Ma, and Percy Liang.
\newblock Data selection for language models via importance resampling.
\newblock In \emph{Advances in Neural Information Processing Systems
  (NeurIPS)}, 2023.

\bibitem[Xu et~al.(2024)Xu, Jiang, Niu, et~al.]{xu2024magpie}
Zhangchen Xu, Fengqing Jiang, Luyao Niu, et~al.
\newblock Magpie: Alignment data synthesis from scratch by prompting aligned
  {LLMs} with nothing.
\newblock \emph{arXiv preprint arXiv:2406.08464}, 2024.

\bibitem[Ye et~al.(2024)Ye, Liu, Sun, et~al.]{ye2024datamixing}
Jiasheng Ye, Peiju Liu, Tianxiang Sun, et~al.
\newblock Data mixing laws: Optimizing data mixtures by predicting language
  modeling performance.
\newblock \emph{arXiv preprint arXiv:2403.16952}, 2024.

\bibitem[Yu et~al.(2025)Yu, Zhang, Zhu, et~al.]{yu2025dapo}
Qiying Yu, Zheng Zhang, Ruofei Zhu, et~al.
\newblock {DAPO}: An open-source {LLM} reinforcement learning system at scale.
\newblock \emph{arXiv preprint arXiv:2503.14476}, 2025.

\bibitem[Yuan et~al.(2024)Yuan, Pang, Cho, et~al.]{yuan2024selfrewarding}
Weizhe Yuan, Richard~Yuanzhe Pang, Kyunghyun Cho, et~al.
\newblock Self-rewarding language models.
\newblock In \emph{International Conference on Machine Learning (ICML)}, 2024.

\bibitem[Zeng et~al.(2023)Zeng, Liu, Du, et~al.]{zeng2023glm}
Aohan Zeng, Xiao Liu, Zhengxiao Du, et~al.
\newblock {GLM-130B}: An open bilingual pre-trained model.
\newblock In \emph{International Conference on Learning Representations
  (ICLR)}, 2023.

\bibitem[Zhang et~al.(2020)Zhang, He, Sra, and Jadbabaie]{zhang2020why}
Jingzhao Zhang, Tianxing He, Suvrit Sra, and Ali Jadbabaie.
\newblock Why gradient clipping accelerates training: A theoretical
  justification for adaptivity.
\newblock In \emph{International Conference on Learning Representations
  (ICLR)}, 2020.

\bibitem[Zhang et~al.(2022)Zhang, Roller, Goyal, Artetxe, et~al.]{zhang2022opt}
Susan Zhang, Stephen Roller, Naman Goyal, Mikel Artetxe, et~al.
\newblock {OPT}: Open pre-trained transformer language models.
\newblock \emph{arXiv preprint arXiv:2205.01068}, 2022.

\bibitem[Zheng et~al.(2023)Zheng, Chiang, Sheng, et~al.]{zheng2023judging}
Lianmin Zheng, Wei-Lin Chiang, Ying Sheng, et~al.
\newblock Judging {LLM}-as-a-judge with {MT-Bench} and {Chatbot Arena}.
\newblock In \emph{Advances in Neural Information Processing Systems
  (NeurIPS)}, 2023.

\bibitem[Zhou et~al.(2023)Zhou, Liu, Xu, et~al.]{zhou2023lima}
Chunting Zhou, Pengfei Liu, Puxin Xu, et~al.
\newblock {LIMA}: Less is more for alignment.
\newblock In \emph{Advances in Neural Information Processing Systems
  (NeurIPS)}, 2023.

\end{thebibliography}
\bibliographystyle{preprint}

\end{document}